\documentclass[letterpaper, 10 pt, conference]{ieeeconf}  

\IEEEoverridecommandlockouts                              

\usepackage{epsfig} 
\usepackage{times} 
\usepackage{amsmath} 
\usepackage{amssymb}  
\usepackage{graphicx}
\graphicspath{{images/}}
\usepackage{blindtext}
\usepackage{subfiles} 
\usepackage{dsfont}
\usepackage{booktabs}
\usepackage{subcaption}
\usepackage{gensymb}
\usepackage{xcolor}
\usepackage{multirow}
\usepackage{adjustbox}

\usepackage{my_commands}

\title{\revised{\LARGE \bf
\name: Learning Base-Pose Sequences for Multi-Object Mobile Manipulation from Top-Down Orthographic Scene Projections}
}

\author{Lakshadeep Naik$^{1}$, Adam Fischer$^{1}$, Daniel Duberg$^{1}$, and Danica Kragic$^{1}$
\thanks{This work was supported by the Swedish Research Council and Knut and Alice Wallenberg Foundation}
\thanks{All authors are with the department of Robotics, Perception, and Learning (RPL), KTH Royal Institute of Technology, Stockholm, Sweden
        {\tt\small laksh,adamfi,dduberg,dani@kth.se}}%
}

\begin{document}

\maketitle
\thispagestyle{empty}
\pagestyle{empty}

\begin{abstract}
\begin{revisedblock}
Mobile manipulators must decide where to position their base and in
which order to grasp objects distributed across one or more workspaces.
Existing sequential planners rely on explicit object poses and
accurate feasibility estimates, whereas visual base-placement methods
address a single manipulation goal. We present \name, a two-stage
framework that plans base-pose sequences from top-down orthographic scene projections. \name separates where
the robot can manipulate from where it should go next: an equivariant
TransporterNet predicts object-conditioned candidate poses and
calibrated manipulation-feasibility probabilities, and a graph-based
reinforcement learning policy selects stops by reasoning
about navigation cost, overlapping object coverage, and observed
outcomes. With ground-truth feasibility, \name~achieves navigation costs
within 1--3\% of the candidate-set minimum while using fewer stops. Under prediction and base-placement errors, its standard and
robustness-aware variants trade navigation efficiency against
failed attempts. In an offline evaluation on 23 real-scene
reconstructions, \name completes all scenes versus 20
for expected-cost solvers, with half as many failed attempts and
fewer stops, but longer paths. We also demonstrate closed-loop execution on a real robot. Our results show that manipulation-oriented base-pose sequencing can
be learned directly from top-down orthographic scene projections.
\end{revisedblock}
\end{abstract}

\section{INTRODUCTION}
\begin{revisedblock}
Multi-object mobile manipulation requires robots to interact with objects distributed across spatially separated workspaces, such as clearing cafeteria tables~\cite{naik2022multi} or collecting items from packing stations. Objects in such environments are often placed on open horizontal
surfaces, where top-down visual representations and overhead grasps
provide a practical  basis for manipulation~\cite{han2018complexity,zeng2021transporter}. However, completing such tasks efficiently requires more than planning individual grasps: the robot must decide where to position its base and in which order to visit different workspaces as illustrated in Fig.~\ref{fig:idea}~\cite{xu2020planning,reister2022combining}.

A single base pose may provide access to multiple objects, but some grasps may be close to the limits of the manipulator's reach and therefore sensitive to base-placement errors. Furthermore, different base poses may provide overlapping object coverage while differing in navigation cost and grasp reliability. The robot must therefore plan a sequence of base poses that collectively enables grasping the target objects while balancing navigation efficiency and task completion. Optimizing navigation cost alone may lead to unreliable grasp
configurations, particularly when feasibility estimates are imperfect
or base-placement errors cause the executed pose to deviate from the
planned pose \cite{naik2024pre}.

\begin{figure}[t]
    \centering
    \includegraphics[width=0.48\textwidth]{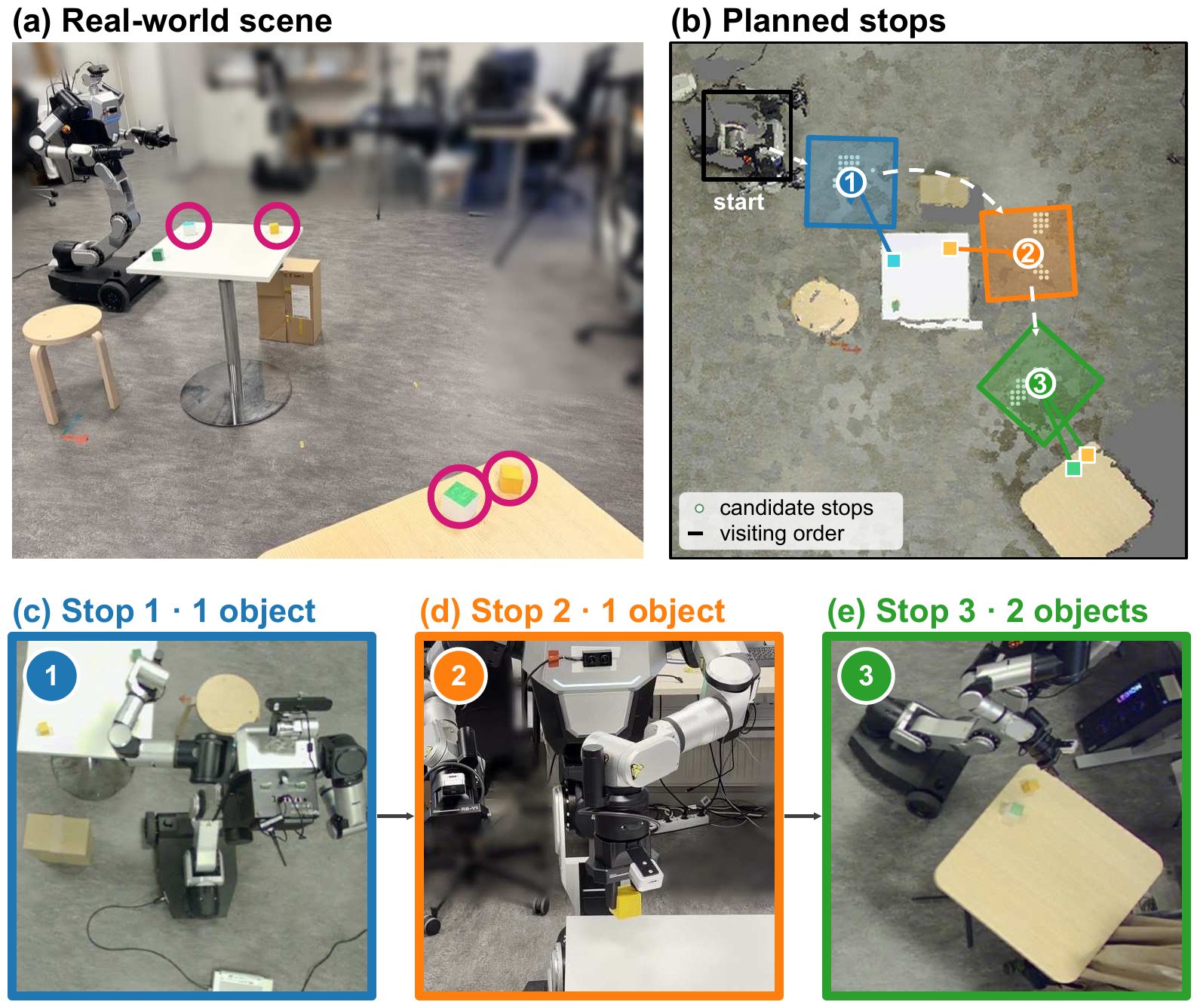}
    \caption{\revised{\textbf{Sequential base-pose planning with \name.}
(a) Real scene with 4 target objects (circled) across 2 tables.
(b) From the orthographic projection, \name~predicts candidate poses
(dots) and selects a sequence; footprints show the selected base
poses, numbers their visit order, and lines the objects grasped.
The robot re-observes the scene and replans after each stop.
(c)--(e) Execution at the three selected poses, grasping one, one,
and two objects, respectively.}}
\label{fig:idea}
    \label{fig:idea}
\end{figure}

Existing sequential base-pose planning methods typically rely
on explicit object poses and geometric feasibility information
~\cite{vafadar2018optimal,xu2020planning,naik2024basenet}.
In contrast, recent visual base-placement methods infer
suitable robot configurations directly from scene observations
but primarily focus on individual manipulation goals
~\cite{hou2024tamma,yang2025mobi}.

Top-down orthographic projections compactly encode the spatial
relationships among the robot, target objects, workspaces, and
obstacles (Fig.~\ref{fig:idea}b). Unlike local egocentric observations, they provide a
common global frame for jointly reasoning about navigation and
grasp-oriented base placement across multiple workspaces. We
therefore investigate sequential base-pose planning directly from
these visual projections.

We propose \name, a two-stage learning-based framework for
sequential base-pose planning from orthographic projections.
In the first stage, we use an equivariant
TransporterNet~\cite{zeng2021transporter,
huang2022equivariant} to predict
grasp-feasible base-pose candidates and their calibrated
feasibility probabilities. In the second stage, a graph-based
reinforcement learning (RL) policy sequentially selects base poses
by reasoning about overlapping object coverage, navigation
costs, and predicted grasp feasibility. In summary, our contributions are threefold:
\begin{itemize}
  \item We propose \name, a two-stage framework that plans base-pose
  sequences for multi-object mobile manipulation directly from
  top-down orthographic projections, separating where the robot can
  manipulate from where it should go next.
  \item We combine an equivariant TransporterNet-based candidate
    generator, which predicts object-conditioned base poses with
    calibrated feasibility probabilities, with a graph-based
    RL policy that sequences the candidates using
    navigation cost, overlapping object coverage, and observed outcomes.
  \item Extensive experiments in simulation and on real-scene
  reconstructions show that \name~plans near-optimal paths under
  ground-truth feasibility and remains effective under imperfect
  predictions and base-placement errors, completing all 23 real
  scenes where expected-cost solvers do not.
\end{itemize}

\end{revisedblock}

\section{RELATED WORK}
\noindent\textbf{State-Based Base-Pose Planning.}
Conventional base-pose planning methods rely on explicit
object poses and geometric scene representations.
Early approaches employed inverse reachability maps (IRMs)
to identify base poses satisfying manipulator reachability
constraints~\cite{vahrenkamp2013robot,makhal2018reuleaux}.
Subsequent methods incorporated navigation and manipulation
costs to improve base placement~\cite{reister2022combining},
while learning-based approaches predict suitable base poses
using explicit state representations and reachability
priors~\cite{jauhri_robot_2022,naik2024pre}.
\name predicts grasp-feasible base poses
directly from visual scene representations without requiring explicit object-pose estimates or an online
manipulation-feasibility model for base-pose selection.

\noindent\textbf{Visual Base-Pose Planning.}
Recent methods have investigated base-pose planning from
visual observations, including egocentric RGB point
clouds~\cite{chai2025n2m}, depth pointclouds~\cite{navarro2025placenet}, RGB-D observations from
multiple onboard cameras~\cite{wu2025moto}, and 3D
Gaussian-splatting-based scene
representations~\cite{hou2024tamma,yang2025mobi}.
These approaches identify suitable robot placements
based on manipulation reachability~\cite{hou2024tamma}, or obstacle awareness~\cite{navarro2025placenet}, 
or downstream manipulation-policy
performance~\cite{chai2025n2m,wu2025moto,yang2025mobi}.
Other methods combine semantic and geometric reasoning, using
VLM-derived affordances to guide geometrically feasible base
placement~\cite{lin2026affordance}.

\begin{revisedblock}

Spatial Action Maps~\cite{wu2020spatial} represent navigation
actions as pixel-aligned locations in overhead scene
observations. Similarly, Transporter Networks and their
equivariant extensions~\cite{zeng2021transporter,huang2022equivariant}
exploit spatial structure to predict manipulation actions
from visual observations. Building on these representations,
we predict grasp-feasible base poses from
orthographic projections. Unlike existing visual
base-placement methods that primarily address individual
manipulation goals, we consider sequential base-pose
planning for multiple objects distributed across
different workspaces.

\noindent\textbf{Sequential Base-Pose Planning.}
Sequential base-pose planning determines both the robot
configurations required to manipulate multiple objects and
the order in which they should be visited. Classical methods
formulate this as a combinatorial optimization problem,
considering object reachability, base-pose coverage, and
navigation cost~\cite{vafadar2018optimal,xu2020planning,sorensen2024planning}.
They can generate efficient base-pose sequences
given accurate grasp-feasibility estimates. However,
imperfect feasibility predictions and base-placement errors
may lead to failed grasps and additional repositioning.
Although these methods can account for such
uncertainty, they require explicit models of grasp reliability.

Learning-based combinatorial optimization methods have
also been proposed for routing problems using neural
sequence models~\cite{vinyals2015pointer,kool2019attention}
and graph-based RL~\cite{khalil2017learning},
typically assuming known costs and constraints.
In mobile manipulation, BaSeNet~\cite{naik2024basenet}
employs graph-based RL to jointly
plan object-grasping order and base-pose sequences from
explicit object poses. However, it does not explicitly
represent varying workspace and obstacle geometry or
account for overlapping object coverage when selecting
base poses. In contrast, \name constructs a graph
from visually predicted base-pose candidates and target
objects, enabling the policy to reason about shared object
coverage and uncertain grasp feasibility across different
scene configurations.

\end{revisedblock}


\begin{figure*}[h]
    \centering
    \includegraphics[width=17.5cm]{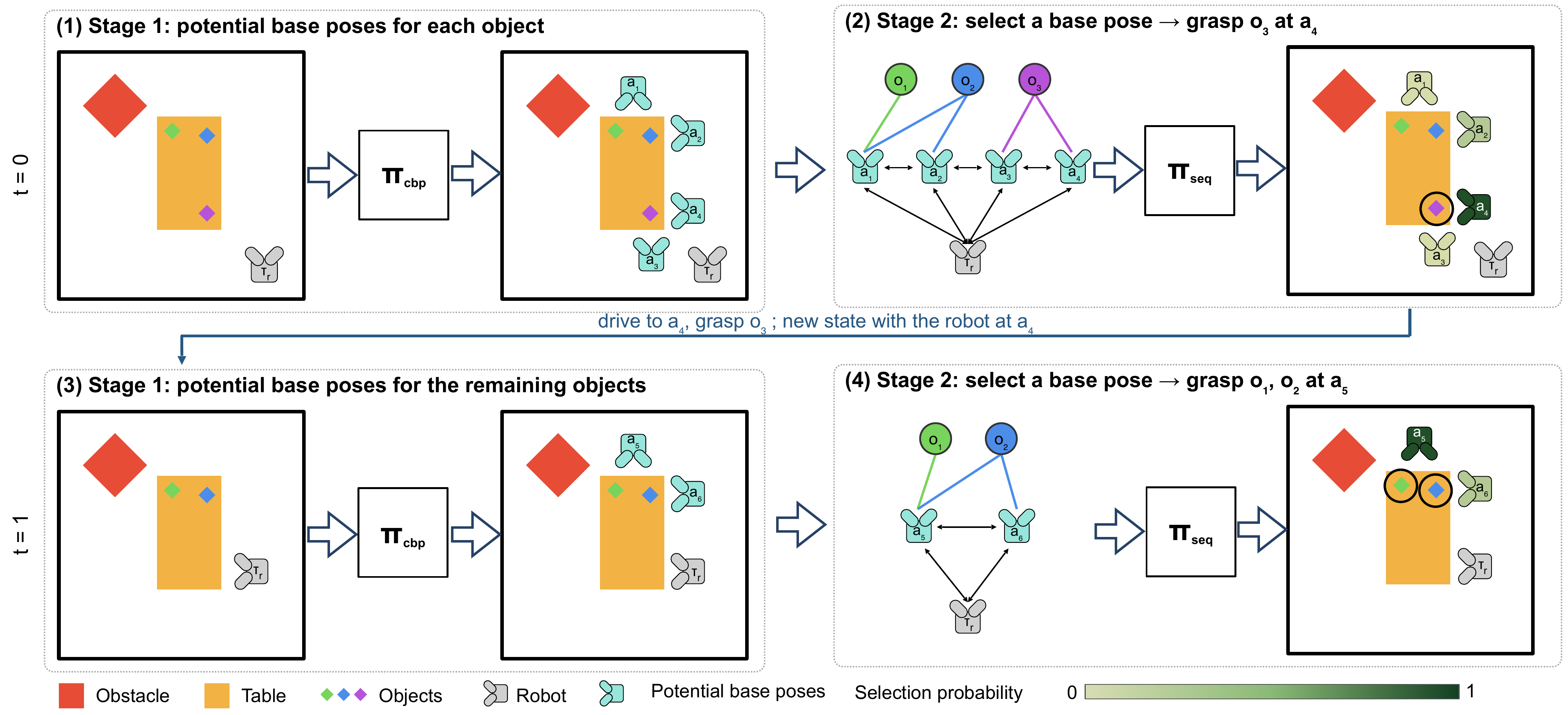}
    \caption{\revised{Overview of \name on a scene with three objects.
    At $t=0$, Stage~1 ($\policybp$) predicts candidate base
    poses for each object (1). Stage~2 builds a graph over objects,
    candidates and the robot, with predicted grasp feasibility and
    travel costs on its edges, from which $\policyobp$ selects
    $a_4$ to grasp $o_3$ (2). At $t=1$, the process repeats for the
    remaining objects (3), and $a_5$ is selected to grasp $o_1$ and
    $o_2$ (4).}}
    \label{fig:arch}
\end{figure*}


\section{PROBLEM FORMULATION}
\begin{revisedblock}
We consider a mobile manipulator tasked with grasping a set of
target objects $\objset=\{\obj{1},\ldots,\obj{N}\}$ distributed
across multiple workspaces. We assume that segmentation masks of the
target objects are provided and that the objects admit top-down
grasps. The robot starts from a base pose $\tau_0$, which varies
across episodes. The objective is to plan a sequence of base poses
for grasping the objects while minimizing navigation cost and
unproductive visits.

This objective couples coverage and routing: the planner must choose
which base poses collectively cover all target objects and in which
order to visit them. Given a finite set of candidate base poses with
known, deterministic grasp feasibility, this is an open covering-tour
problem \cite{current1989covering} starting from $\tau_0$. In our setting, however, candidate
poses and their object coverage are inferred from visual observations
and may be incorrect; base-placement errors can change grasp feasibility
at execution, and the remaining objects and candidates change after
every visit. The problem is therefore an online, uncertain variant of
covering-tour planning, in which decisions must be revised from
observed grasp outcomes.

\noindent\textbf{Observations.}
At decision step $t$, the scene is represented by a top-down
orthographic RGB-D projection and segmentation masks:
\begin{equation}
    \state_t^{\mathrm{vis}} =
    \{\statergb_t, \statedepth_t,
    \maskrobot_t, \maskset_t\},
\end{equation}
where $\statergb_t \in \R^{3\times H\times W}$ and
$\statedepth_t \in \R^{1\times H\times W}$ denote the RGB
and depth images, respectively. The binary mask
$\maskrobot_t$ identifies the robot, while
$\maskset_t=\{\maskobj{i,t}\mid \obj{i}\in\objset_t\}$
contains the masks of the remaining target objects
$\objset_t\subseteq\objset$. The formulation is agnostic to how the
projection is obtained: it may be rendered from fused external
cameras, as in our experiments, or from a map built by the robot.

\noindent\textbf{Actions and Transitions.}
At each decision step $t$, the robot selects a base pose
$\action_t\in\actionspace=\setwo$. The executed base pose
may differ from the planned pose due to placement errors:
\begin{equation}
    \tau_{t+1}=\action_t\oplus\epsilon_t,
\end{equation}
where $\epsilon_t$ denotes the placement error and
$\oplus$ denotes pose composition. At the reached pose,
the robot attempts top-down grasps of accessible objects
and observes their success or failure. Successfully grasped
objects are removed from $\objset_t$, and the process
continues until termination.

\noindent\textbf{Objective.}
Let $T$ denote the number of visited base poses,
$\ell(\tau_t,\tau_{t+1})$ the collision-free navigation
path length between consecutive poses, and $e_t$ an
indicator that no object was successfully grasped
during visit $t$. We seek a sequential policy that minimizes
\begin{equation}
    \label{eq:planning_objective}
    J =
    \mathbb{E}\left[
        \sum_{t=0}^{T-1}
        \left(
            \ell(\tau_t,\tau_{t+1})
            +\lambda_e e_t
        \right)
        +\lambda_r|\objset_T|
    \right],
\end{equation}
where $\lambda_e$ and $\lambda_r$ penalize unproductive
visits and remaining objects, respectively. The policy
selects subsequent poses based on the visual observations,
robot configuration, and previous manipulation outcomes.

\end{revisedblock}

\section{\name}
\name consists of two stages (Fig.~\ref{fig:arch}): Stage~1 predicts
candidate base poses for each remaining target object with a learned
policy $\policybp$, and Stage~2 sequentially selects among them with
a graph-based policy $\policyobp$.

\begin{figure*}[h]
    \centering
    \includegraphics[width=17.5cm]{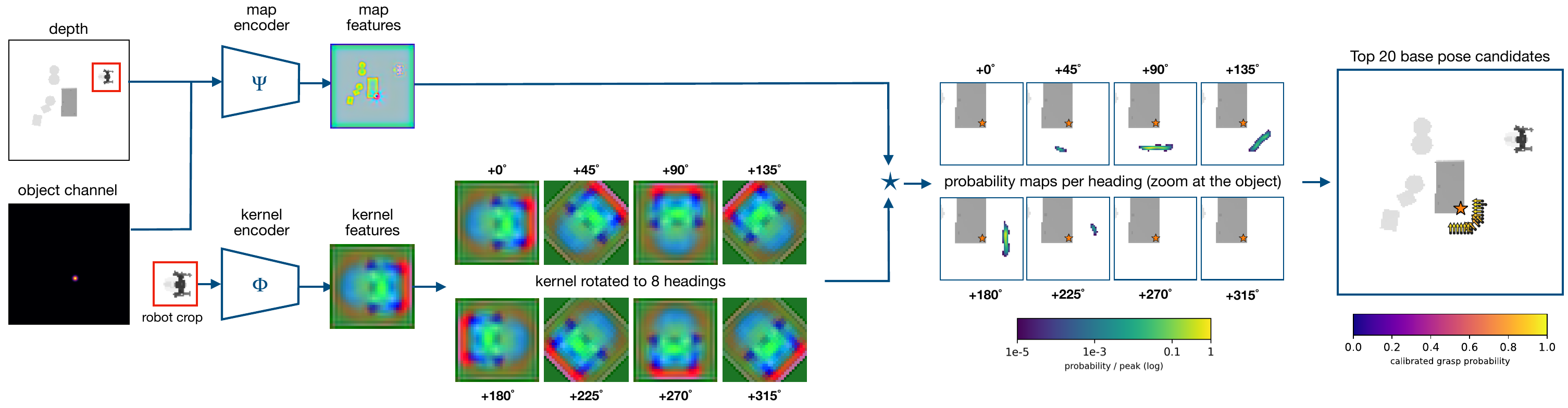}
    \caption{\revised{\textbf{Stage 1: Object-conditioned base-pose candidate
    generation.} The map encoder $\Psi$ processes the orthographic depth
    image and target-object mask; the kernel encoder $\Phi$ processes a
    robot-centered crop. The kernel is rotated to $K=8$ orientations and
    cross-correlated ($\star$) with the map features, giving a
    distribution over all $(u,v,\theta)$ poses, from which up to 20
    calibrated candidates are selected.}}
    \label{fig:tnsp_arch}
\end{figure*}

\subsection{Stage 1: Learning Potential Base Poses}
\label{ss:lpbp}

\noindent\textbf{Candidate Base-Pose Prediction.}
For each remaining target object $\obj{i}\in\objset_t$,
we learn a policy $\policybp$ that predicts potential base poses
for top-down grasping. We discretize the continuous base-pose
space into image coordinates $(u,v)$ and $K=8$ orientations,
spaced $45^\circ$ apart relative to the robot's current heading:
\begin{equation}
    \actionspacedis =
    \{1,\ldots,W\}\times\{1,\ldots,H\}
    \times\{\theta_k\}_{k=1}^{K}.
\end{equation}
A base pose is considered valid if the robot can be placed
without collision, the target object satisfies the distance
and facing constraints, and a collision-free IK solution
exists for grasping. Specifically, the target must lie within
$0.9$ m and $\pm30^\circ$ of the robot's forward direction.
The valid set for object $\obj{i}$ is defined as
\begin{equation}
\label{eq:valid_bp}
\begin{split}
\mathcal{A}_{i,t}^{\mathrm{valid}}
=\big\{\action\in\actionspacedis \mid\,
&\neg\collision{(\action)}
\land\ik{(\action,\obj{i})}\\
&\land\visible{(\action,\obj{i})}
\big\},
\end{split}
\end{equation}
where $\visible{(\action,\obj{i})}$ denotes the distance
and facing constraints.

\noindent\textbf{Learning via Equivariant TransporterNet.}
We implement $\policybp$ using an Equivariant
TransporterNet~\cite{huang2022equivariant}.
Base-pose feasibility exhibits spatial equivariance:
translating or rotating the scene correspondingly transforms
the set of feasible base poses. We exploit this property
through rotation-aware feature correlation.

As illustrated in Fig.~\ref{fig:tnsp_arch}, the map encoder
$\Psi$ extracts features from the orthographic depth image
and target-object mask,
$\mathbf{x}_{i,t}=[\statedepth_t,\maskobj{i,t}]$,
while the kernel encoder $\Phi$ processes 
robot-centered crop $\robotcrop_t$. The encoded kernel
is rotated to $K$ discrete orientations and
cross-correlated with the map features to obtain
a score for each candidate base pose:
\begin{equation}
\label{eq:transport}
Q_{i,t}(\action)=
\left[
\mathcal{R}_{\theta_k}
\big(\Phi(\robotcrop_t)\big)
\star\Psi(\mathbf{x}_{i,t})
\right]_{u,v},
\end{equation}
where $\action=(u,v,\theta_k)$,
$\mathcal{R}_{\theta_k}$ denotes kernel rotation,
and $\star$ denotes cross-correlation.
Following Transporter Networks~\cite{zeng2021transporter}, the
resulting scores are normalized using a single softmax over all
$K\times H\times W$ poses, yielding a multimodal distribution
$p_{i,t}(\action)$ over candidate base poses.

\begin{revisedblock}

\noindent\textbf{Supervised Training.}
Since multiple base poses may be valid for an object, we maximize the
probability assigned to the valid set:
\begin{equation}
\label{eq:stage1_mass_loss}
\mathcal{L}_{\mathrm{mass}}
=
-\log
\sum_{\action\in\mathcal{A}_{i,t}^{\mathrm{valid}}}
p_{i,t}(\action).
\end{equation}
Because the softmax values are relative scores rather than independent
feasibility probabilities, we sum $p_{i,t}$ over the $3\times3$
spatial neighborhood of each pose at the same heading to obtain
$m_{i,t}(\action)$. We jointly learn the feasibility mapping
$\hat{p}_{i,t}(\action)=
\sigma(\alpha\log m_{i,t}(\action)+\beta)$
using a binary cross-entropy loss $\mathcal{L}_{\mathrm{BCE}}$ on
ground-truth feasibility. For the robust variant, the target is the
fraction of base-placement perturbations, including the nominal pose,
from which the grasp succeeds, and a pose is considered valid when
this fraction is at least $0.5$. The overall objective is
\begin{equation}
\label{eq:stage1_loss}
\mathcal{L}
=
\mathcal{L}_{\mathrm{mass}}
+
\lambda_{\mathrm{BCE}}\mathcal{L}_{\mathrm{BCE}}.
\end{equation}

\noindent\textbf{Candidate Selection.}
For each object, we take the 20 poses with highest
$\hat{p}_{i,t}$ among those satisfying the distance and facing
constraints. Their union forms $\mathcal{C}_t$, and
$\hat{p}_{i,t}$ provides the candidate--object edge features used by
Stage~2.

\subsection{Stage 2: Learning Sequential Base-Pose Selection}
\label{ss:obp}

\noindent\textbf{Sequential Base-Pose Policy.}
Given the candidate base poses $\mathcal{C}_t$ and their
calibrated grasp-feasibility probabilities predicted by
Stage 1, we learn a policy $\policyobp$ that sequentially
selects base poses for grasping the remaining target objects.
The policy jointly considers navigation cost, predicted
grasp feasibility, and overlapping object coverage.
We represent the planning problem as a heterogeneous
graph and train the policy using RL.

\noindent\textbf{Graph Representation.}
At each decision step $t$, we construct a heterogeneous
graph $\mathcal{G}_t$ comprising a global node, candidate
base-pose nodes, and object nodes. The global node encodes
task progress, including the number of steps taken and
remaining objects. Each candidate node encodes its position
relative to the robot, navigation cost from the current
robot position, and the number of remaining objects it may
grasp. Object nodes encode their relative positions and
a binary indicator $r_{k,t}$ specifying whether object
$\obj{k}$ remains to be grasped.

We define two types of edges. Candidate--object edges
connect each base pose $\action_i$ to the objects $\obj{k}$
for which it was retained by Stage~1, with calibrated
grasp-feasibility probabilities $\hat{p}_{k,t}(\action_i)$
as edge features. A candidate may connect to multiple
objects, explicitly capturing overlapping object coverage.
Completed objects retain their existing edges with
$r_{k,t}=0$, while edges corresponding to failed grasp
attempts are removed. Candidate--candidate edges connect
each base pose to its eight nearest candidates based on
collision-free navigation path length, with $d_{ij,t}$
denoting the corresponding edge cost.

\begin{figure}[t]
    \centering
    \includegraphics[width=0.95\columnwidth]{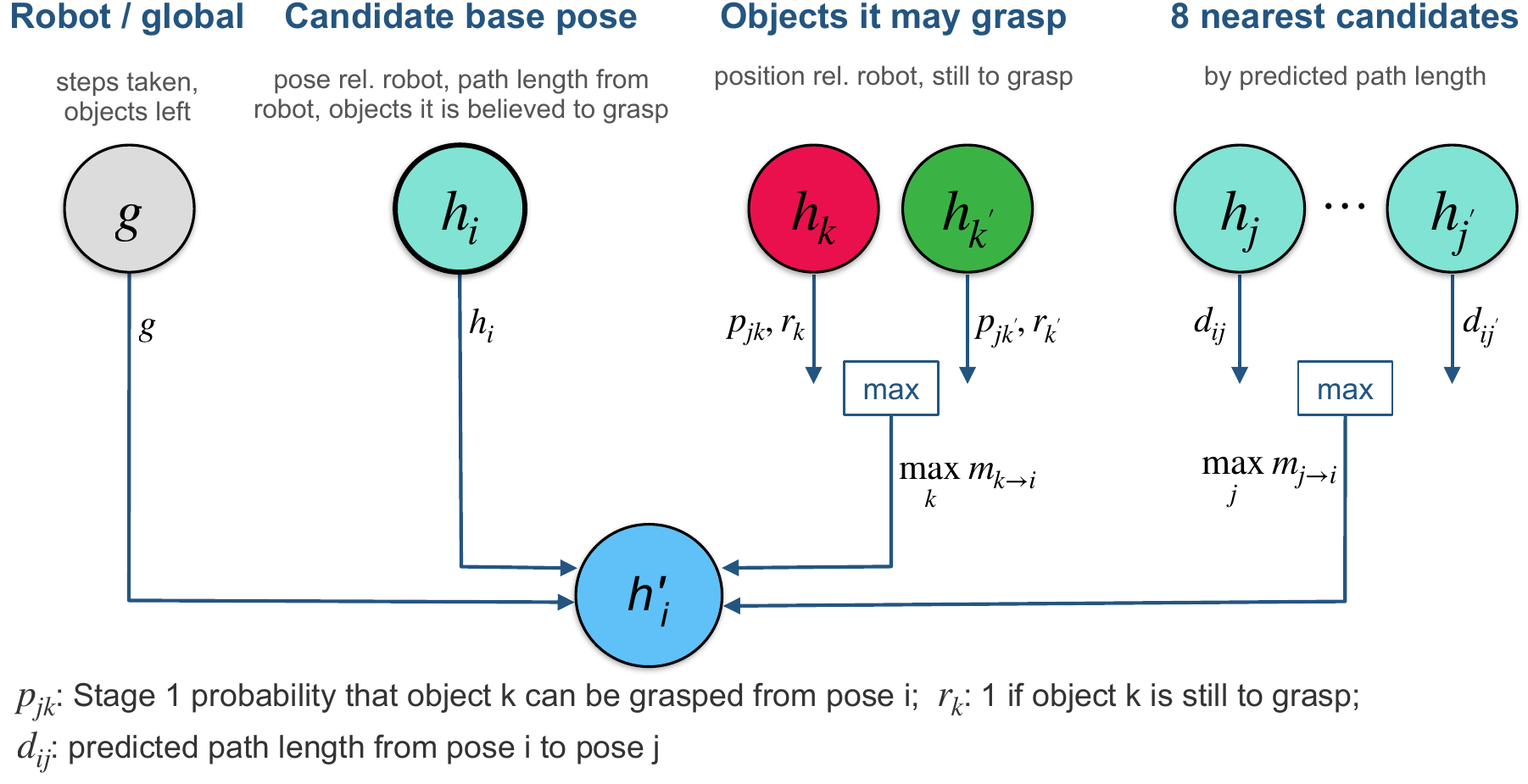}
    \caption{\revised{\textbf{Stage 2: Graph-based candidate encoding.}
    Each candidate base-pose embedding is updated by aggregating information from the global node, associated objects, and neighboring candidate poses. The decision-step index $t$ is omitted for clarity.}}
    \label{fig:encoder}
\end{figure}

\noindent\textbf{Graph Encoder.}
We employ a heterogeneous message-passing GNN with
type-specific encoders that project node features into
a shared latent space. As illustrated in
Fig.~\ref{fig:encoder}, candidate nodes aggregate messages from associated objects and neighboring candidate poses,
incorporating grasp-feasibility probabilities, object
completion status, and navigation costs. Messages from
the two neighborhoods are aggregated separately using
element-wise max pooling.

Object embeddings are subsequently updated using messages
from their associated candidates, enabling reasoning
about overlapping object coverage. The global embedding
is updated using aggregated candidate and object features
to capture the overall planning context. Repeated message
passing produces context-aware candidate embeddings for
base-pose selection.

\noindent\textbf{Base-Pose Selection.}
An MLP decoder computes a selection score for each candidate
using its embedding and the global embedding. An action mask
excludes navigation-unreachable candidates and those with
no remaining grasp opportunities. A softmax over the
eligible candidates defines the base-pose selection policy
$\policyobp$.

\noindent\textbf{Sequential Planning and Learning.}
After selecting a base pose, the robot navigates to the
corresponding configuration and attempts to grasp the
associated remaining objects. Successfully grasped objects
are marked as completed, while failed candidate--object
associations are recorded and excluded from future decisions.
Stage 1 then predicts candidates for the remaining objects,
and the graph is reconstructed using the updated robot pose,
task progress, and previous grasp outcomes.

We train $\policyobp$ using Proximal Policy Optimization
(PPO)~\cite{schulman2017proximal}. Following
Eq.~\ref{eq:planning_objective}, the reward penalizes
navigation distance and unproductive visits, with a terminal
penalty for ungrasped objects. The value function is estimated
from the global embedding and max-pooled candidate embeddings.
During training, actions are sampled from the policy
distribution, whereas evaluation selects the candidate with
the highest probability.

\end{revisedblock}


\section{EXPERIMENTS}
\begin{revisedblock}

\noindent\textbf{Tasks.}
We evaluate our approach on two multi-object mobile
manipulation tasks in Isaac Sim using the RB-Y1 mobile
manipulator (Fig.~\ref{fig:tasks}). \textbf{Task 1}
consists of a single table with 1--5 target objects
and surrounding obstacles, averaging 3.05 objects
per scene. \textbf{Task 2} considers a more complex
environment with two tables, 1--10 target objects,
and 8--12 obstacles, averaging 5.20 objects per scene.
Both tasks randomize table and obstacle shapes, sizes, and placements,
as well as the initial robot base pose. Manipulation is restricted to top-down
grasps, and each target object is guaranteed to be
graspable from at least one collision-free, IK-feasible
base pose.

\noindent\textbf{Implementation Details.}
The orthographic projections have a resolution of
$160\times160$ pixels, covering a $6.4\times6.4$\,m
area at 4\,cm per pixel. Stage~1 uses $32\times32$
robot-centered crops and 8 discrete base
orientations. The Stage~2 GNN has a hidden dimension
of 128 and 3 message-passing rounds, with each
candidate connected to its 8 nearest candidates.
The reward coefficients are set to $\lambda_e=2$\,m
for unproductive base-pose visits and
$\lambda_r=10$\,m for each remaining object at episode termination.

\begin{figure}[t]
    \centering
    \begin{subfigure}[t]{0.48\linewidth}
        \centering
        \includegraphics[width=\linewidth]{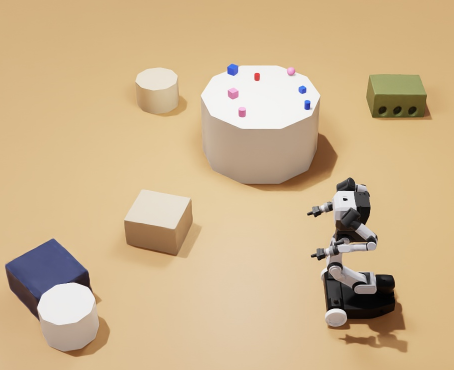}
        \caption{Task~1: single workspace}
        \label{fig:task1}
    \end{subfigure}\hfill
    \begin{subfigure}[t]{0.48\linewidth}
        \centering
        \includegraphics[width=\linewidth]{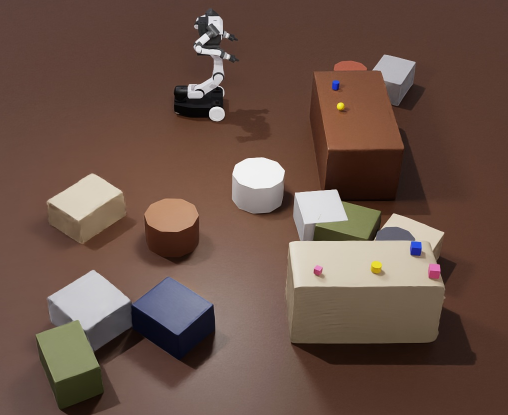}
        \caption{Task~2: two workspaces}
        \label{fig:task2}
    \end{subfigure}
    \caption{\revised{Evaluation tasks: (a) single-table manipulation (Task~1) and (b) two-table manipulation (Task~2).}}
    \label{fig:tasks}
\end{figure}

\noindent\textbf{Training.}
For each task, we generate 9,220 training scenes and 1,020
test scenes. Ground-truth grasp feasibility is obtained using an offline grasp checker. Stage 1 is trained with supervised learning on these labels. Stage 2 is trained
using PPO with candidate base poses and feasibility predictions from Stage 1. Navigation costs are collision-free path lengths computed on an
occupancy grid derived from the orthographic depth image.

\noindent\textbf{Evaluation Metrics.}
\textbf{Success rate} (Succ.) is the percentage of episodes in which
all target objects are grasped within $2N$ base-pose visits.
\textbf{Path overhead} (Path) is the percentage increase in path
length over the ground-truth candidate-set optimum for the same
scene, evaluated on successful episodes.
\textbf{Stops} and \textbf{Fails} are the average number of
base-pose visits and failed grasp attempts per scene, and the
\textbf{first-try rate} (First) is the percentage of objects grasped
on their first attempt. For real scenes, we also report
\textbf{grasp robustness} (Robust), the fraction of perturbed base
placements for which the grasps remain feasible under the robot's
motion planner.

\noindent\textbf{Baselines.}
We compare against two greedy heuristics and two combinatorial
optimization methods commonly used in multi-object base-pose
planning~\cite{vafadar2018optimal,xu2020planning,reister2022combining}.
\textbf{Object greedy} selects the nearest remaining object
and its closest feasible base pose, whereas \textbf{Pose greedy}
selects the nearest base pose covering at least one remaining
object. \textbf{Min-distance} and \textbf{Min-stops} are exact
dynamic-programming solvers that minimize navigation distance and
base-pose visits, respectively, the latter breaking ties by
distance. 
Both exact solvers are optimal over the finite candidate set supplied
for each scene.

We evaluate these methods using either ground-truth feasibility
or Stage~1 predictions. With predicted feasibility, all methods
remove grasped objects and failed candidate--object associations
after each visit, and the exact solvers additionally apply
\textbf{replanning} (RP) from the current robot pose.
\textbf{Thresholded} variants accept candidate--object pairs with
$\hat{p}\geq\delta$, where $\delta\in\{0.5,0.9\}$.
\textbf{Expected-cost} (EC) variants instead account for predicted
grasp reliability: \textbf{Greedy-EC} minimizes navigation distance
per expected grasp, while \textbf{Min-distance-EC} and
\textbf{Min-stops-EC} penalize expected failures using
$\kappa\sum_j(1-\hat{p}_{ij})$. All methods use the same
navigation-cost representation within each evaluation setting.

BaSeNet~\cite{naik2024basenet} also learns sequential base-pose
planning but assumes a fixed single-table workspace and does not
model varying workspace geometry or obstacles. We therefore do not
include it as a direct baseline.

\subsection{How Close to Optimal Is the Learned Sequencing?}
\label{ss:q1}

We first isolate sequential planning from Stage~1 prediction
errors by providing all methods with ground-truth grasp
feasibility and navigation costs. We compare our Stage~2
policy, trained with ground-truth inputs, against the
greedy heuristics and exact optimization methods.
Since all methods successfully grasp every object under
these conditions, we evaluate navigation path-length
overhead relative to the Min-distance optimum and the
number of base-pose visits (Table~\ref{tab:true_inputs}).

\begin{table}[t]
\centering
\caption{\revised{Sequencing with ground-truth feasibility (1020 test scenes
per task).}}
\label{tab:true_inputs}
\setlength{\tabcolsep}{4pt}
\begin{tabular*}{\columnwidth}{@{\extracolsep{\fill}}lcccc@{}}
\toprule
& \multicolumn{2}{c}{Task 1} & \multicolumn{2}{c}{Task 2} \\
\cmidrule(lr){2-3}\cmidrule(lr){4-5}
Method & Path$\downarrow$ & Stops$\downarrow$
       & Path$\downarrow$ & Stops$\downarrow$ \\
\midrule
Object greedy & +9.3\% & 2.98 & +14.9\% & 5.03 \\
Pose greedy   & +4.8\% & 3.02 & +7.8\%  & 5.16 \\
Ours & +1.2\% & 2.63
              & +2.9\% & 4.46 \\
\midrule
Min-distance & 0      & 2.81 & 0      & 4.77 \\
Min-stops    & +0.3\% & 2.44 & +0.4\% & 4.17 \\
\bottomrule
\end{tabular*}
\end{table}

With ground-truth feasibility, the learned sequencer approximates the candidate-set navigation optimum and outperforms the greedy heuristics. The exact Min-stops solver achieves both lower path overhead and fewer stops, indicating that the benefit of learned sequencing must be assessed under imperfect feasibility predictions.

\subsection{How Accurate Are the Stage~1 Predictions?}
\label{ss:q2}

We evaluate Stage~1 against ground truth on the test scenes
(Table~\ref{tab:stage1_quality}), considering the top-20 candidates
per object before probability thresholding. We report
\textbf{top-1 and top-5 precision}, the \textbf{area under the ROC
curve} (AUC), the \textbf{expected calibration error} (ECE), and
\textbf{precision and recall} (P/R) at the two thresholds.
\textbf{Coverage} is the fraction of objects with at least one truly
feasible pose among their top-20 candidates.

\begin{table}[t]
\centering
\caption{\revised{Stage 1 prediction quality (1020 test scenes per
task), evaluated on the top-20 candidates per object before
thresholding.}}
\label{tab:stage1_quality}
\footnotesize
\setlength{\tabcolsep}{3pt}
\renewcommand{\arraystretch}{1.05}
\begin{tabular*}{\columnwidth}{@{\extracolsep{\fill}}lcc@{}}
\toprule
Metric & Task 1 & Task 2 \\
\midrule
Top-1 / top-5 prec.$\uparrow$
    & 96.1 / 89.3\% & 97.0 / 88.6\% \\
AUC$\uparrow$
    & 0.91 & 0.93 \\
ECE$\downarrow$
    & 2.0\% & 0.7\% \\
P/R ($\hat{p}\geq0.5$)$\uparrow$
    & 87.3 / 93.1\% & 89.1 / 95.5\% \\
P/R ($\hat{p}\geq0.9$)$\uparrow$
    & 95.2 / 49.5\% & 95.3 / 63.7\% \\
\midrule
Coverage$\uparrow$
    & 100\% & 99.96\% \\
\bottomrule
\end{tabular*}
\end{table}

Near-complete coverage shows that Stage~1 rarely omits all
feasible options for an object. The remaining uncertainty lies
in individual candidate--object associations: raising the
threshold exchanges recall for precision. This motivates
passing calibrated probabilities to the sequencer rather than
treating all retained candidates as equally reliable.

\subsection{How Sensitive Is Planning to Stage~1 Errors?}
\label{ss:q3}

We evaluate the impact of Stage~1 prediction errors by
comparing performance under ground-truth and predicted
feasibility on the same test scenes
(Fig.~\ref{fig:sensitivity}). Such errors may exclude
feasible base poses or introduce false-positive grasp
opportunities. We compare thresholded and expected-cost
planning strategies to assess how they balance task
completion and navigation efficiency.

\begin{figure}[t]
  \centering
  \includegraphics[width=\columnwidth]{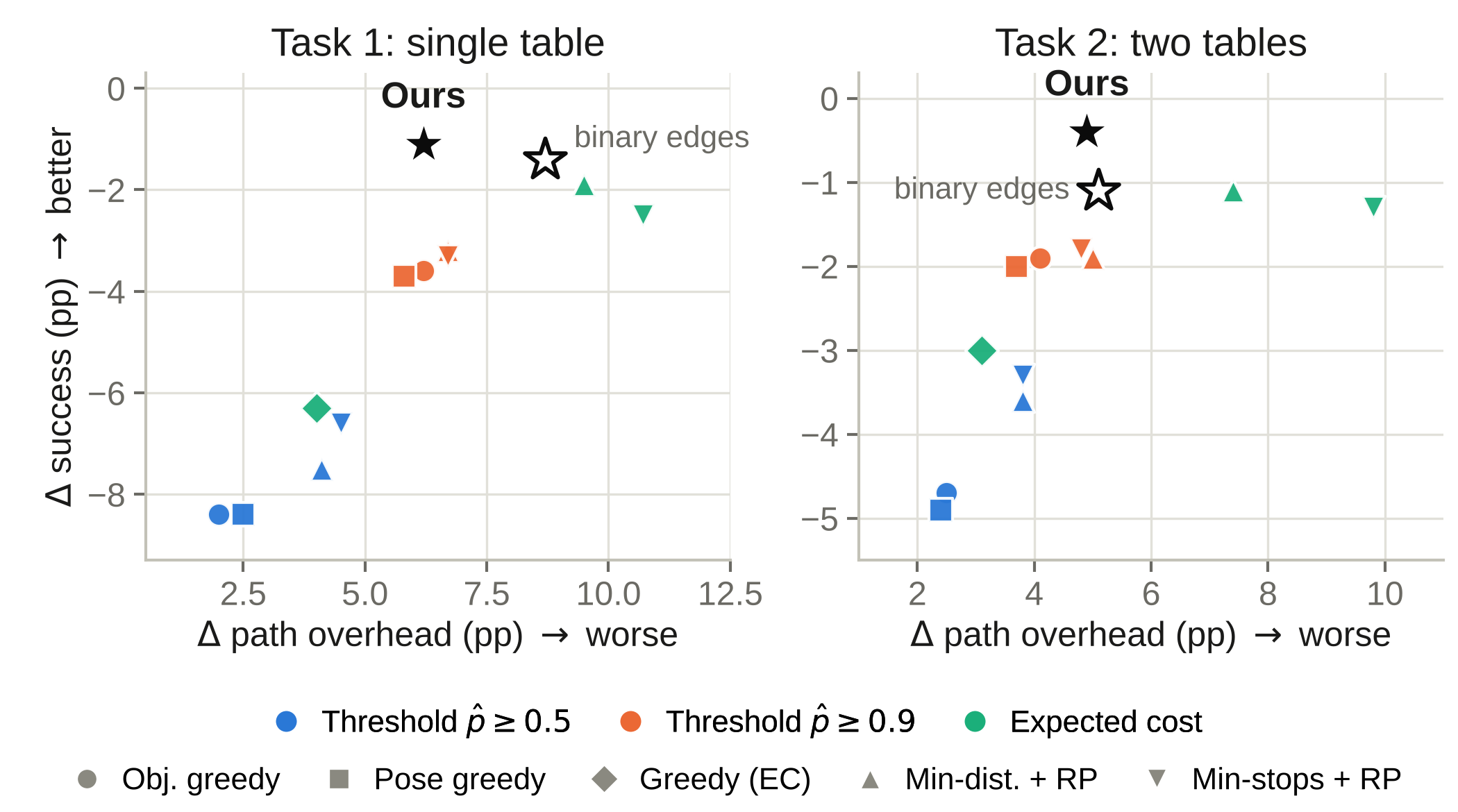}
  \caption{\revised{Sensitivity to Stage~1 prediction errors.
  Change in task success versus navigation-path overhead
  relative to ground-truth inputs. Color indicates how
  predicted feasibility is used; marker shape indicates the
  planner. RP: replanning; EC: expected cost
  ($\kappa=8$\,m).}}
  \label{fig:sensitivity}
\end{figure}

Fig.~\ref{fig:sensitivity} shows a trade-off between task
completion and navigation efficiency. Stricter thresholds
reduce the loss in success but increase path overhead, while
expected-cost solvers recover success through larger detours.
Our policy achieves the smallest success loss without the
path increase of the exact expected-cost solvers. Its
binary-edge ablation performs worse, demonstrating the benefit
of using calibrated feasibility probabilities.

\subsection{How Robust Is Planning to Base-Placement Errors?}
\label{ss:q4}

In practice, the robot may not reach its planned base pose
exactly. We evaluate the full pipeline under base-placement
errors by perturbing the executed pose after each navigation
step, with position errors sampled uniformly within a
5\,cm disk and heading errors within $\pm10^\circ$.

We compare against Min-distance-EC + RP and Min-stops-EC + RP, and
evaluate two robustness-aware variants of our policy:
\textbf{Ours + Err.}, trained with base-placement perturbations in
Stage~2, and \textbf{Ours + Err. + Robust}, which additionally uses a
robust Stage~1 trained with perturbation-based grasp-feasibility
targets. All methods are evaluated on 200 test scenes per
task (Table~\ref{tab:robustness}).

\begin{table}[t]
\centering
\caption{\revised{Robustness to base-placement errors (200 scenes per task;
$\kappa=8$\,m).}}
\label{tab:robustness}
\footnotesize
\setlength{\tabcolsep}{6pt}
\renewcommand{\arraystretch}{1.05}
\begin{tabular}{@{}lccccc@{}}
\toprule
Method & Succ.$\uparrow$ & Path$\downarrow$ &
Stops$\downarrow$ & Fails$\downarrow$ & First$\uparrow$ \\
       & (\%) & (\%) & & & (\%) \\
\midrule
\multicolumn{6}{@{}l}{\textit{Task 1}} \\
Min-distance-EC + RP         & 96.5 & \textbf{+9.4} & 3.15 & 0.59 & \textbf{89.7} \\
Min-stops-EC + RP     & 95.0 & +10.9 & \textbf{2.83} & 0.91 & 82.4 \\
Ours                  & \textbf{97.0} & +10.3 & 3.00 & 0.77 & 82.2 \\
Ours + Err.           & 96.5 & +13.6 & 2.97 & 0.63 & 86.5 \\
Ours + Err. + Robust    & \textbf{97.0} & +13.1 & 2.85 & \textbf{0.49} & 88.4 \\
\midrule
\multicolumn{6}{@{}l}{\textit{Task 2}} \\
Min-distance-EC + RP         & \textbf{96.0} & \textbf{+9.0} & 5.37 & 1.11 & 88.6 \\
Min-stops-EC + RP     & 95.0 & +12.1 & \textbf{5.02} & 1.68 & 81.9 \\
Ours                  & \textbf{96.0} & +11.2 & 5.05 & 1.11 & 86.3 \\
Ours + Err.           & 95.0 & +21.4 & 5.15 & 1.06 & 88.8 \\
Ours + Err. + Robust    & \textbf{96.0} & +22.5 & 5.19 & \textbf{0.96} & \textbf{90.0} \\
\bottomrule
\end{tabular}
\end{table}

Error-aware training shifts the operating point from
navigation efficiency toward grasp reliability. Robust
Stage~1 predictions produce the clearest reduction in failed
attempts while maintaining success, but require longer routes,
especially in Task~2. The standard policy is preferable when
navigation dominates cost, whereas robust variants are
preferable when failed grasps are more costly.

\subsection{Can a VLM Replace Either Stage?}
\label{ss:vlm}

We evaluate whether a vision-language model (VLM),
Qwen3.8-27B~\cite{qwen38} with reasoning enabled, can replace both
stages or Stage~2 alone, on 100 test scenes per task. In
\textbf{VLM (direct)}, the model receives top-down RGB and depth
images, marked target objects and robot, geometric task constraints,
and outcomes of previous visits, and predicts base poses. In
\textbf{VLM (Stage~1)}, it selects among Stage~1 candidates given
their predicted feasibility and navigation costs. Both settings use
the same grasp checker and replan after each visit.

VLM (direct) completes only 13\% and 4\% of scenes in Tasks~1 and~2.
Although most of its proposed grasps satisfy the stated distance and
facing constraints, 82\% of its visits are unproductive: kinematic
and collision feasibility is not captured by geometric rules in a
prompt. VLM (Stage~1) is a strong sequencer, matching our policy in
success, stops, and failed grasps, but with longer paths (+11\%
vs.\ +8\% path overhead on average). 
Per replanning step, our policy, Pose Greedy, and the exact solvers
require approximately $0.5$\,s, while Object Greedy requires
$0.15$--$0.25$\,s, on an RTX 2000 Ada GPU. The VLM requires
$5$--$6$\,min on an A100 GPU.

\subsection{Does the Approach Transfer to Real Observations?}
\label{ss:q5}

\noindent\textbf{Setup.}
We collected 25 real-world scenes, each containing two
tables arranged in different layouts and five to six
5\,cm cubes (Fig.~\ref{fig:idea}).
Three calibrated external RGB-D cameras observe the scene,
and their point clouds are fused into an orthographic
projection using UFOMap~\cite{duberg2020ufomap}.
The target objects and robot are segmented from the fused
RGB projection. Both stages are trained exclusively in
simulation and applied to real-scene observations without
fine-tuning. Two scenes are excluded because neighboring
cubes obstruct each other's grasps under the arm planner's
2\,cm collision padding, leaving 23 evaluable scenes.

\noindent\textbf{Evaluation Protocol.}
Offline evaluation gives all methods identical captured observations
and isolates planning from localization, online perception,
navigation, and grasp-execution errors. It therefore measures transfer
to real observations and planning quality rather than end-to-end
physical execution. At each selected pose, the arm planner evaluates
top-down grasps with both arms, and feasible cubes are removed
virtually before replanning.

Table~\ref{tab:real} compares true feasibility, direct VLM planning,
and Stage~1 predictions. Path overhead for Stage~1 methods is computed
on the 19 commonly completed scenes. Robustness is the fraction of ten
perturbed placements for which the planned grasps remain feasible.

\begin{table}[t]
\centering
\caption{\revised{Offline evaluation on 23 real scenes using the robot's arm
planner. Path is computed on the 19 scenes
completed by all Stage~1 methods.}}
\label{tab:real}
\footnotesize
\setlength{\tabcolsep}{6pt}
\renewcommand{\arraystretch}{1.05}
\begin{adjustbox}{max width=\columnwidth}
\begin{tabular}{@{}lccccc@{}}
\toprule
Method & Succ.$\uparrow$ & Path$\downarrow$ &
Stops$\downarrow$ & Fails$\downarrow$ & Robust$\uparrow$ \\
       & & (\%) & & & \\
\midrule
\multicolumn{6}{@{}l}{\textit{True feasibility}} \\
Min-distance & 23/23 & \textbf{0.0} & 3.48 & 0 & 0.68 \\
Min-stops    & 23/23 & +0.3 & \textbf{3.17} & 0 & \textbf{0.70} \\
Ours         & 23/23 & +4.6 & 3.48 & 0 & 0.64 \\
\midrule
\multicolumn{6}{@{}l}{\textit{Image only}} \\
VLM (direct) & 1/23 & -- & 10.13 & 15.09 & 0.80 \\
\midrule
\multicolumn{6}{@{}l}{\textit{Stage~1 predictions}} \\
VLM (Stage~1)        & 22/23 & \textbf{+32.3} & 6.04 & 2.57 & 0.71 \\
Min-distance-EC + RP & 20/23 & +33.2 & 6.91 & 3.00 & 0.71 \\
Min-stops-EC + RP    & 20/23 & +34.9 & 6.57 & 3.00 & 0.68 \\
Ours                 & \textbf{23/23} & +40.6 & 5.22 & 1.48 & 0.79 \\
Ours + Err.          & \textbf{23/23} & +49.7
                     & \textbf{4.57} & \textbf{0.57}
                     & \textbf{0.83} \\
\bottomrule
\end{tabular}
\end{adjustbox}
\end{table}

\begin{figure*}[t]
    \centering
    \includegraphics[width=\textwidth]{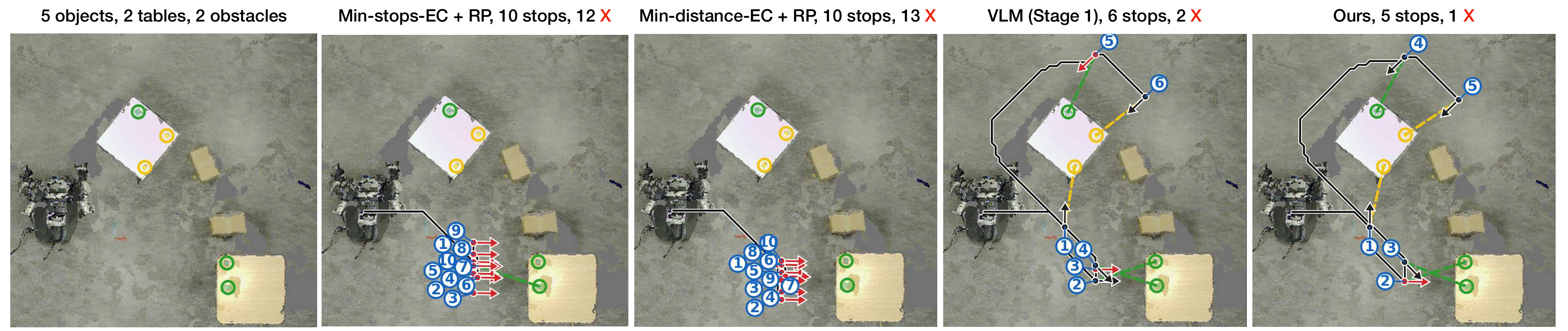}
    \caption{\revised{Illustrative real-scene failure case with confident Stage~1 errors at
the lower table. Arrows show ordered base poses and headings; red
marks failed grasps and dashed lines successful grasps. Given the same
inputs, the expected-cost solvers exhaust the stop budget by retrying
nearby poses, while the VLM and \name recover after one or two failures.}}
    \label{fig:real_methods}
\end{figure*}


\noindent\textbf{Results.}
With true feasibility, the learned sequencer transfers with only a
small loss. On real scenes, Stage~1 retains at least one feasible
candidate for every object but is overconfident: selected candidates
have mean $\hat{p}=0.94$ although only 75\% are feasible.
Errors are also spatially correlated: candidates neighboring an
infeasible pose are infeasible 56\% of the time, compared with 25\%
overall. Consequently, the expected-cost solvers retry nearby poses,
whereas the VLM and our policy recover after 1-2 failures
(Fig.~\ref{fig:real_methods}). Our policy is the only Stage~1 method
to complete every scene; placement-error training reduces failed
attempts but lengthens the route. We also executed the full pipeline
closed-loop on the RB-Y1, re-capturing the orthographic view after
each stop (Fig.~\ref{fig:idea} and supplementary video).

\end{revisedblock}

\section{CONCLUSION AND FUTURE WORK}
\begin{revisedblock}
We presented \name, a two-stage framework combining visual
base-pose prediction with graph-based RL for sequential multi-object
mobile manipulation. With ground-truth feasibility, the learned
sequencer approaches the minimum candidate-set navigation cost while
using fewer stops. Under prediction and base-placement errors, its
standard and robustness-aware variants provide different trade-offs
between navigation efficiency, visits, and failed attempts. The
simulation-trained policy additionally transfers to an offline
evaluation on real-scene observations without fine-tuning.


A key limitation is that the current formulation assumes that target
objects are visible in the orthographic projection and reachable
through top-down grasps. Future work could condition candidate
generation and sequencing on diverse grasp poses and richer task
constraints, and use language conditioning
to express task-specific preferences. Moreover, the distance and facing constraints used to define valid
base poses could be replaced by a policy-mobilization
criterion~\cite{yang2025mobi,chai2025n2m}, labeling a pose as valid
when a behavior-cloned manipulation policy succeeds from it. This
would enable base-pose sequencing for learned stationary manipulation
policies rather than only motion-planned top-down grasps.

\end{revisedblock}






\bibliographystyle{IEEEtran}
\typeout{}
\bibliography{references}

\end{document}